\documentclass[conference]{IEEEtran}
\IEEEoverridecommandlockouts

\def\BibTeX{{\rm B\kern-.05em{\sc i\kern-.025em b}\kern-.08em
    T\kern-.1667em\lower.7ex\hbox{E}\kern-.125emX}}

\usepackage{multirow}
\usepackage{graphicx} 
\usepackage[caption=false]{subfig}
\usepackage{amssymb}
\usepackage{booktabs}
\usepackage{pifont}
\usepackage{url}

\title{SpyroCloud: SE(3) Object Pose Distribution Estimation in Point Clouds
\thanks{This work was supported by Fabrikant Vilhelm Pedersen og Hustrus Legat through the project Pose Histograms, in part by Innovation Fund Denmark through the project MADE ReAct, and by the SDU I4.0-Lab.}
}

\author{\IEEEauthorblockN{1\textsuperscript{st} Frederik Hagelskjær*}
\IEEEauthorblockA{\textit{SDU Robotics} \\
\textit{The Mærsk Mc-Kinney} \\ 
\textit{Møller Institute} \\
\textit{University of Southern Denmark}\\
Odense, Denmark \\
frhag@mmmi.sdu.dk}
~\\
\and
\IEEEauthorblockN{2\textsuperscript{nd} Dirk Kraft}
\IEEEauthorblockA{\textit{SDU Robotics} \\
\textit{The Mærsk Mc-Kinney} \\ 
\textit{Møller Institute} \\
\textit{University of Southern Denmark}\\
Odense, Denmark \\
kraft@mmmi.sdu.dk}
\and
\IEEEauthorblockN{3\textsuperscript{rd} Thorbjørn Mosekjær Iversen}
\IEEEauthorblockA{\textit{SDU Robotics} \\
\textit{The Mærsk Mc-Kinney} \\ 
\textit{Møller Institute} \\
\textit{University of Southern Denmark}\\
Odense, Denmark \\
thmi@mmmi.sdu.dk}
}

\begin{document}
\maketitle
\begin{abstract}
In this paper, we present, to the best of our knowledge, the first learning-based method for hierarchical grid-based estimation of full \textbf{SE(3)} pose distributions directly from point clouds. Pose distributions are very important for reliable robotics, as they ensure predictable behavior in object handling. This method complements existing methods that use RGB data by extending the modality to point clouds. Specifically, we use the framework of the RGB-based method SpyroPose, but adapt it to point cloud data by introducing a transformer-based backbone, a voxel lookup table, and an adapted MLP head structure. Our method is compared with SpyroPose, and, interestingly, the two methods show different strong points. This demonstrates the importance of different modalities. Source code is available at \url{https://github.com/fhagelskjaer/spyrocloud}
\end{abstract}

\section{Introduction}

Object pose estimation is integral to robotic automation; it enables robots to handle unstructured environments without dedicated feeding solutions, such as fixtures or mechanical systems. This flexibility enables a shift from traditional mass-production robotics to small-batch and one-of-a-kind production. However, conventional object pose estimation provides only a single-point estimate, assuming no uncertainty \cite{sundermeyer2023bop, hodan2024bop}. In many scenarios, however, this assumption does not hold, and visual ambiguity can lead to erroneous pose estimates. Wrong pose estimates can cause production errors, resulting in flawed products, halted production, or damage to the production line. 

Therefore, interest has shifted to estimating not only the object pose but also its uncertainty. In this regard, object pose distributions have shown promising results. By estimating full pose distributions, potential symmetries can be detected without prior modeling, allowing a more flexible system than simply predicting a unimodal distribution \cite{iversen2022ki,brossard2020new,murphy2021implicit}. However, providing \textbf{SE(3)} pose distributions at high resolution has been considered infeasible, as such work has mainly been limited to \textbf{SO(3)} \cite{iversen2022ki, murphy2021implicit}. 

\begin{figure}[ht]
    \centering
    \includegraphics[width=0.85\linewidth]{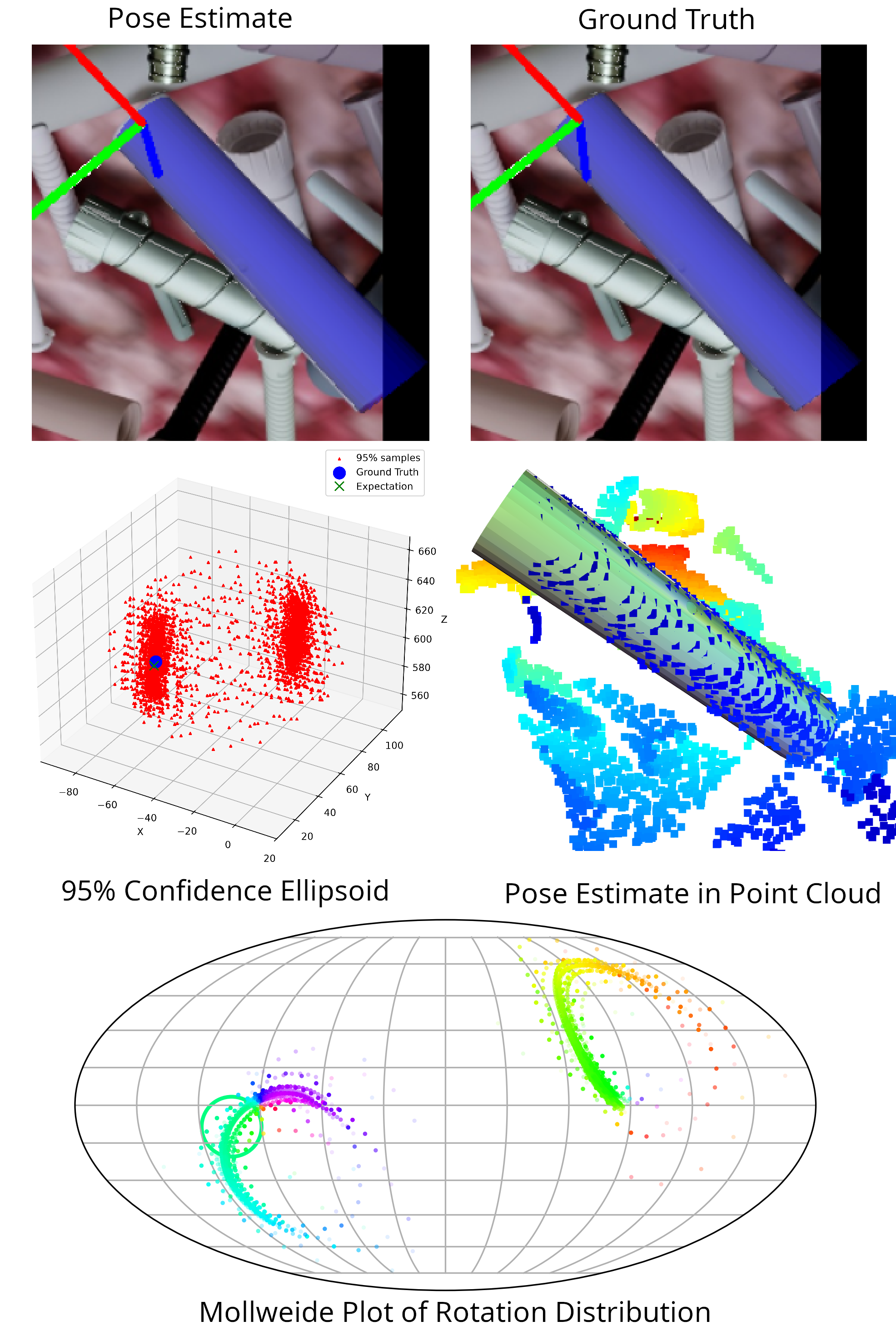}
    \caption{Pose estimation result using the expected pose (top left) compared with the ground truth (top right). Middle left shows the 95\% confidence ellipsoid along with the expected translation and the ground truth. Middle right shows the pose estimate in the point cloud. The bottom shows the Mollweide plot of the rotation uncertainty. The point cloud data provides a very precise pose. As the object rotation is ambiguous, the Mollweide plot shows two crescent distributions.
    }
    \label{fig:frontpage}
\end{figure}

To solve this, SpyroPose \cite{haugaard2023spyropose} introduced the \textbf{SE(3)} pyramid, which starts by computing probabilities at a coarse resolution. It then recursively expands the most probable poses into denser resolutions while propagating the uncertainties. By focusing on the most probable poses, SpyroPose covers \textbf{SE(3)} while running at 16.1 frames per second. 

A limitation of SpyroPose and similar methods \cite{hsiao2024confronting,brazi2025corr2distrib} is that they all only work in the RGB image modality. In this work, we introduce SpyroCloud, an extension of SpyroPose to point cloud data. Using point clouds instead of images provides several advantages \cite{tychola2024deep}. It works when no color information is available, such as in low light, or in situations such as fog, rain, or snow, where classic image sensors cannot obtain data. We also show that in single-view pose estimation, our point cloud-based method obtains a lower average translation error than the RGB-based method. Additionally, the use of a pose pyramid to represent the pose distribution, for both SpyroPose and our method, allows for principled sensor fusion in future work.

\section{Related Work} 
 
Estimating a single object pose is insufficient when the observation is ambiguous due to object symmetries, occlusions, sensor noise, or missing discriminative features. In such cases, several poses can explain the same observation, motivating methods that estimate a probability distribution over pose rather than a single pose estimate. Earlier learning-based approaches primarily focused on distributions over rotations, while more recent methods have extended distribution estimation to the full \textbf{SE(3)} pose space. 
 
\subsection{Pose Distribution Estimation} 
 
Several representations have been proposed for modeling pose uncertainty. Parametric approaches represent orientation uncertainty using predefined probability distributions, such as Bingham and von Mises-based models \cite{peretroukhin2020smooth, prokudin2018deep}. While computationally compact, such parameterizations restrict the types of represented distributions and are therefore less suitable for many complex pose ambiguities. 
 
Non-parametric approaches instead represent the probability density directly. Implicit-PDF \cite{murphy2021implicit} represents arbitrary distributions on \textbf{SO(3)} using a neural network that, conditioned on an RGB image, evaluates the probability density of a candidate rotation. This representation can express complex multimodal and continuous distributions arising from object symmetries without explicitly specifying the symmetry. Ki-Pode \cite{iversen2022ki} similarly addresses pose ambiguity using an implicit distribution derived from image features associated with object keypoints. However, these methods only consider rotational distributions and do not directly model the complete translational and rotational uncertainty on \textbf{SE(3)}.
 
SpyroPose \cite{haugaard2023spyropose} extends non-parametric distribution estimation to the complete \textbf{SE(3)} pose space. Instead of densely evaluating a high-resolution six-dimensional pose grid, SpyroPose organizes \textbf{SE(3)} into a hierarchical pose pyramid. Only regions containing poses with high probability are recursively expanded, allowing increasingly fine pose distributions to be evaluated efficiently. This enables arbitrary multimodal distributions to be represented while avoiding exhaustive evaluation of the complete high-resolution pose space. However, SpyroPose estimates the distribution from RGB images and obtains pose-dependent features by projecting object keypoints into image feature maps. 
 
An alternative direction is to directly learn generative models on the pose manifold. Hsiao et al. \cite{hsiao2024confronting} introduce score-based diffusion directly on \textbf{SE(3)} to represent ambiguities in monocular 6D object pose estimation. Rather than explicitly evaluating a discretized probability grid, the learned score function enables samples to converge toward likely regions of the pose distribution. More recently, SE(3)-PoseFlow \cite{jin2026se} applies flow matching directly on the \textbf{SE(3)} manifold and represents the resulting distribution using pose samples. These generative approaches provide flexible representations of complex multimodal distributions, but obtaining a distribution requires iterative or sample-based inference rather than directly evaluating probabilities on a structured pose grid. 
 
Corr2Distrib \cite{brazi2025corr2distrib} takes a correspondence-based approach. It learns symmetry-aware descriptors and local reference frames for object surface points and uses individual 2D--3D correspondences to generate rotation hypotheses. These hypotheses are subsequently refined using PnP and pose scoring to construct a 6D pose distribution. This allows ambiguities in the correspondences themselves to contribute to identifying multiple valid poses. However, similar to the previous methods, Corr2Distrib operates on RGB observations rather than directly exploiting the 3D geometry available from point cloud sensors. 
 
\subsection{Pose Distributions from Point Clouds} 
 
Despite the widespread use of depth sensors in robotic manipulation, comparatively little work has addressed learning explicit full \textbf{SE(3)} pose distributions directly from point clouds. While several ICP-based methods have been developed \cite{iversen2017prediction, maken2020estimating, maken2021stein}, their reliance on geometric matching means that their uncertainty estimates are strongly affected by sensor noise and missing data. 

Recent approaches have explored diffusion models for addressing pose ambiguity in point cloud-based object pose estimation. GenPose \cite{zhang2023genpose} formulates category-level object pose estimation as a conditional generative modeling problem. A score-based diffusion model generates multiple pose hypotheses from partially observed point clouds, while an energy-based model estimates their relative likelihoods to facilitate hypothesis filtering and aggregation. DiffusionReg \cite{jiang2023diffusionreg} formulates point cloud registration as a denoising diffusion process on \textbf{SE(3)}, iteratively refining the transformation between two point clouds. More recently, Möller et al. \cite{moller2025particle} propose a particle-based approach for instance-level object pose estimation that employs \textbf{SE(3)}-equivariant point cloud features and score-based diffusion to generate multiple pose hypotheses. While these approaches exploit the generative capabilities of diffusion models, they represent uncertainty through sets of sampled hypotheses, which are typically refined, selected, or aggregated into a final estimate. In contrast, our approach employs a hierarchical discretization of \textbf{SE(3)}, following SpyroPose \cite{haugaard2023spyropose}, explicitly assigning probability mass to regions of the pose space and thereby facilitating direct probability density evaluation and uncertainty quantification without relying on the empirical distribution of sampled poses.

A different learning-based method for estimating pose ambiguity using only colorless 3D point clouds was introduced in \cite{11372092}. Here, local point features are matched against transformed object keypoints, and the consistency of these features is used to estimate the likelihood of candidate poses. However, the method models only restricted rotational ambiguities, specifically object revolution and reflection, whereas our method represents arbitrary distributions over the full \textbf{SE(3)} pose space.

\begin{figure}[t]

    \centering
    \includegraphics[width=0.89\linewidth]{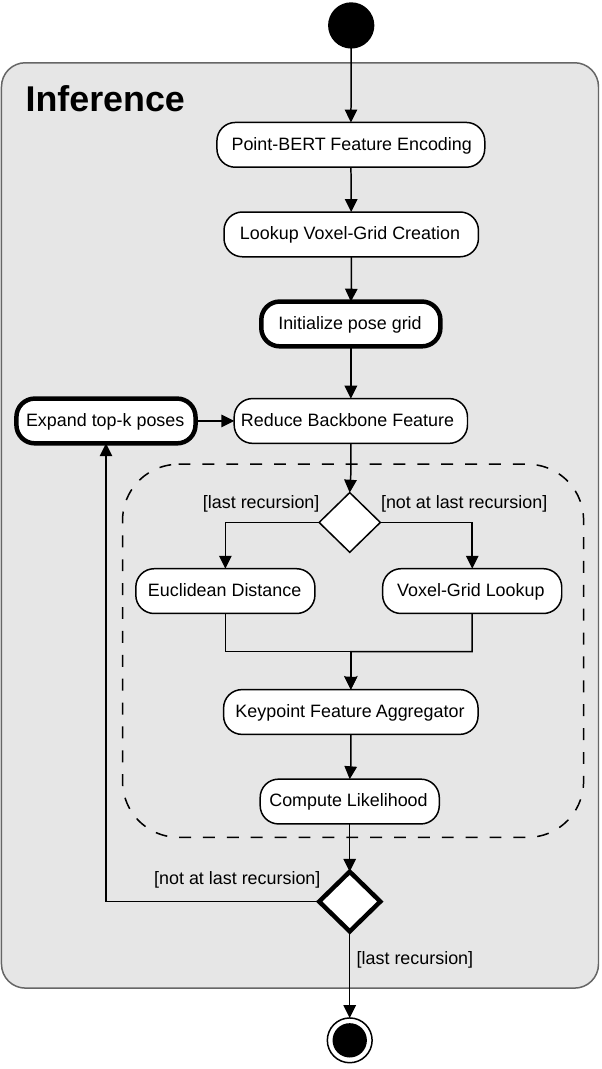}
    \caption{Activity diagram of our method during inference. The actions with bold outlines are structural parts reused from SpyroPose. The first three actions are only computed once for each observation, before the pose distribution is estimated. The actions inside the dashed lines are computed for each pose, and are thus the computationally expensive parts.
    }
    \label{fig:network}
\end{figure}

\section{Method}

The method presented in this paper computes the \textbf{SE(3)} pose distribution for an object from a segmented point cloud. We use a hierarchical pose pyramid similar to the method presented in SpyroPose \cite{haugaard2023spyropose}, which computes pose distributions from RGB images. We first describe the SpyroPose pose sampling used in our method, and then explain in detail the novel feature sampling in 3D point clouds for efficient runtime. Finally, we describe methods for using the \textbf{SE(3)} pose distribution for robotics tasks.

\subsection{Pose Pyramid}
Our method uses the hierarchical pose sampling presented in SpyroPose \cite{haugaard2023spyropose}. The pose grid consists of combined position and rotation grids. The \textbf{SO(3)} rotation grid is created using the HEALPix grid \cite{gorski2005healpix} with an added tilt component \cite{yershova2010generating}. At the first recursion, the rotation grid consists of 72 rotations. 
In SpyroPose, the translation grid has two different initializations. One grid is a cube centered around the estimated pose, $t_{est}$, where the side length of the cube is the radius of the object's bounding sphere. Alternatively, the grid consists of the same cube, elongated along the viewing ray through $t_{est}$. The side length along this axis is made proportional to the estimated depth, and the grid is sheared so that the elongated axis follows the viewing ray rather than the camera's z-axis. This makes it possible to handle the added depth uncertainty that typically occurs in monocular pose estimation. For our method, we use the cubic grid, as 3D-based vision does not have the same z-direction uncertainty as monocular vision. For both types of translation grids, the first recursion consists of eight positions, namely the corners of the cube. 

By combining the 72 rotations and eight translations, the pose grid in the first recursion consists of 576 poses. The likelihood of each pose is then computed, and after sorting, the \textit{top-k} poses are expanded with two new poses per dimension, resulting in 64 new poses for each expanded pose at double the resolution of the previous layer. Without the hierarchical sampling, obtaining the resolution of the final level, at seven recursions, would require approximately $4\times10^{13}$ poses. However, by expanding only the \textit{top-k} poses, with $k = 512$, this results in 32,768 new poses at each recursion.

During expansion, the probabilities of the previous poses are propagated to the expanded poses, thereby ensuring that actual probabilities are found in the final recursion. The pose estimate is then found as the expected value, and the confidence interval is found by sorting each pose by its distance to the pose estimate and computing the cumulative probability. The pose at the desired confidence in the cumulative probability is the expected uncertainty. An activity diagram of the inference process is shown in Fig.~\ref{fig:network}.

\subsection{Adaptation to Point Clouds}

In SpyroPose, the probabilities for each pose are computed by projecting the keypoints into the scene and extracting features from the backbone. We use a similar approach with keypoints, but adapt the feature extraction to fit the point cloud data. Our feature extraction is comparable to the method presented in \cite{11372092}, but we have made several changes to adapt it to uncertainty estimation in \textbf{SE(3)}.

\subsubsection{Point Cloud Backbone}

Compared with the Dynamic Graph CNN (DGCNN) backbone in \cite{11372092}, we use the transformer-based Point-BERT network \cite{yu2022point}, pre-trained on ULIP-2 \cite{xue2024ulip}, as the backbone. While the ULIP-2 configuration of Point-BERT is for classification, we adapt it to return features for each of the sampled points. As Point-BERT samples 512 points using farthest point sampling, this is the size of the backbone point cloud. This down-sampling is beneficial, as it makes the subsequent neighbor search much less computationally expensive.


\subsubsection{Keypoint Extraction}

\begin{figure}[t]

    \centering
    \includegraphics[width=0.89\linewidth]{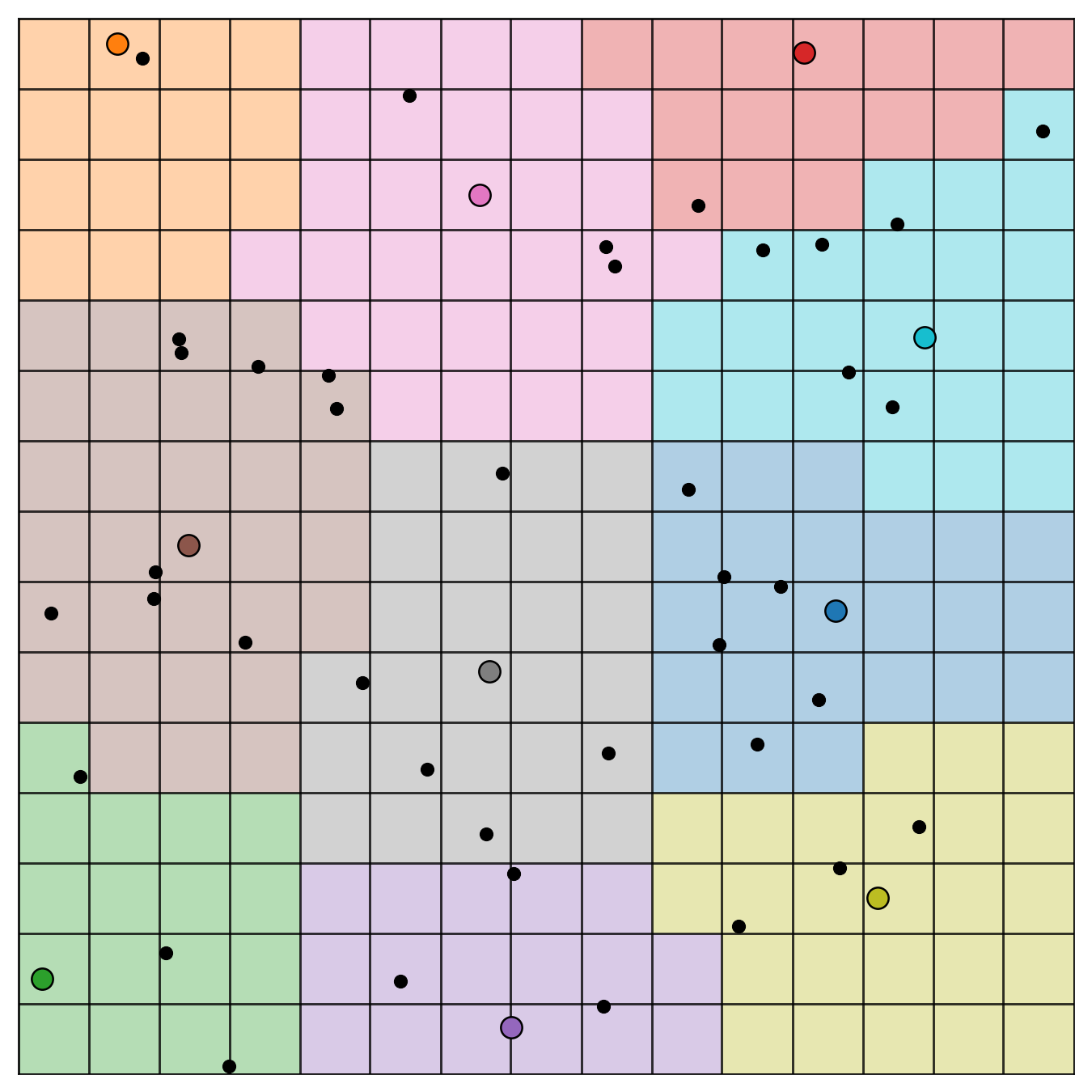}
    \caption{2D illustration of the voxel grid lookup table with each cell colored according to the nearest backbone point. The remaining points not used as backbone points are shown in black. 
    }
    \label{fig:voxelexample}
\end{figure}

As in SpyroPose, the keypoints are sampled on the surface of the object model using farthest point sampling, and we use 32 keypoints by default. For each tested pose, the keypoints are transformed into the scene and matched with the nearest backbone point. In \cite{11372092}, the keypoint-scene matches are found using the Euclidean distance. However, because we sample a very large number of poses to compute the \textbf{SE(3)} uncertainty, this becomes very time-consuming. Instead, we use a voxel grid lookup table to find the nearest neighbor. While more advanced voxel types exist to compensate for quantization errors \cite{chang2025accelerating}, we simply use a standard voxel grid. The standard grid is used to save time, both during lookup and during grid creation, as the grid is created at runtime. To compensate for quantization errors, at the last recursion we compute the exact Euclidean distance without the voxel lookup. To speed up this computation, we exclude scene points that had no keypoint matches in the previous recursion. This exclusion generally halves the number of points used in this final Euclidean search. 

Without this reduction, the number of Euclidean distances computed per recursion is the number of poses times the number of keypoints times the number of backbone points: $32,768 \times 32 \times 512 = 536,870,912$. In contrast, the voxel grid is built only once per observation, before the pose distribution is estimated. Computing the indices of a voxel grid with side length 50 requires $50^3 \times 512 = 64,000,000$ distance computations, after which each keypoint match in the recursions is a single lookup. The voxel grid thus provides a significant speedup, as shown in the ablation study.

\subsubsection{Adapted Head}

In both SpyroPose and \cite{11372092}, the likelihood for each pose is found by concatenating the features found at each keypoint and then processing this vector with three subsequent MLPs. However, the model head in \cite{11372092} integrates not only keypoint features but also the distance between keypoints and the backbone point cloud.  In \cite{11372092}, the 512-dimensional output feature from each backbone point is first fed through an MLP to reduce it to a 64-dimensional vector. The 3-dimensional distance vector is also fed through an MLP to 64 dimensions, and the concatenated features are then reduced to a 64-dimensional vector for the subsequent MLPs. 

We also use this distance feature in our method, but with a simpler feature combination to further reduce runtime. When processing the backbone points in the model head, the very large number of poses tested means the same computations are performed repeatedly. Instead, we process the backbone points at each recursion before running the model head, similar to SpyroPose. To further reduce time, we concatenate the 3-dimensional distance vector to the 64-dimensional feature vector and then process it through the subsequent MLPs, without further pre-processing.

\subsection{Uncertainty of Symmetries}
\label{sec:method:symmetries}

As previously stated, the confidence interval is found by sorting each pose by its distance to the expected pose and searching through the cumulative probability to find the distance at the desired value. This confidence interval, however, is for the complete \textbf{SE(3)} pose. 

For many object types and tasks, symmetric poses are also acceptable, such as grasping a cylinder or inserting a nail. It is, therefore, desirable to measure the uncertainty when disregarding specific symmetries. One approach is to build the symmetry into the system \cite{hagelskjaer2025arrowpose, kriegler2026towards}, making the model disregard symmetries during training. 

We do not use this approach because it limits the model's usability; instead, we handle symmetries at inference. One possible way to do this is similar to the symmetry-aware score used for the LINEMOD dataset \cite{hinterstoisser2012model}, but adapted to the pose grid. Here, the expected pose is transformed with all symmetries of the object, and the distance between each tested pose and the expected pose is taken as the smallest distance to any of the symmetric poses. This approach covers discrete symmetries well. However, it is not feasible for our method, as the continuous symmetries we consider must be sampled at a high resolution, and computing the minimum distance over all sampled symmetries for every pose in the grid greatly increases the runtime.

We instead handle continuous symmetries by combining the symmetry axis with SpyroPose's cumulative-distance approach. SpyroPose's distance between two poses combines a translational and a rotational term. We keep the translational term but replace the rotational term with the angle between the symmetry axis of the expected pose, $\mathbf{a}$, and that of the tested pose, $\mathbf{b}$:

\begin{equation}
\label{eq:cylinder}
\theta = \arccos\left( \frac{\mathbf{a} \cdot \mathbf{b}}{\|\mathbf{a}\| \, \|\mathbf{b}\|} \right)
\end{equation}

We then sort each pose by this combined distance and find the confidence interval. The resulting interval is therefore still sensitive to translation errors and to any tilt of the symmetry axis, but is invariant to rotations about the axis. This method can also be adapted to cover continuous symmetries with 180-degree rotations by taking the absolute value of $\mathbf{a} \cdot \mathbf{b}$. For a cylinder, this metric expresses whether the position and the orientation of the axis have been matched correctly, while disregarding the rotation about the axis.

\section{Experiments}

To test the effectiveness of our developed method, we compare it with SpyroPose on the T-LESS dataset used in the SpyroPose paper and on the ITODD dataset \cite{drost2017introducing}. We also compare against the point cloud-based method in \cite{11372092} by showing results for reflection and rotation. 

\subsection{Training}
As in SpyroPose, one model is trained per object on the synthetic physically based rendered (PBR) training images of the BOP challenge \cite{sundermeyer2023bop}. All instances with a visible fraction above 10\% are used, with 5\% of the images used for validation. The same noise augmentation as in \cite{11372092} is used for all training. As in SpyroPose, the model is trained for 50,000 iterations with a batch size of eight using AdamW with a one-cycle learning rate schedule, a maximum learning rate of $3\times10^{-4}$, and 10\% warm-up. 

\subsection{Comparison with SpyroPose}

\begin{table}[t]
    \centering
    \caption{\textbf{SE(3)} distribution estimation results on T-LESS. Log-likelihood (LL)\textuparrow{}.}
    \label{tab:multiview}
    \vspace{0.2em}
        \begin{tabular}{llrrrrr}
            Data & Method & Avg. & 1 & 14 & 25 & 27\\
            \toprule
            \multirow{3}{*}{PBR} & SpyroPose & 21.6 & 22.4 & 20.5 & 22.6 & 20.9 \\
            \ & Ours             & \textbf{25.2} & \textbf{27.5} & 23.6 & \textbf{26.5} & 23.1 \\
            \ & Ours (test aug.) & 24.5 & 25.1 & \textbf{23.7} & 25.8 & \textbf{23.5} \\
            \hline
            \multirow{2}{*}{Real} & SpyroPose & \textbf{18.8} & \textbf{16.9} & \textbf{17.5} & \textbf{20.8} & \textbf{20.0}\\
            \ & Ours & 13.8 & 10.1 & 12.8 & 17.0 & 15.2\\
            \bottomrule
        \end{tabular}
    \vspace{-1em}
\end{table}

\begin{figure}[t]

    \centering
    \includegraphics[width=0.89\linewidth]{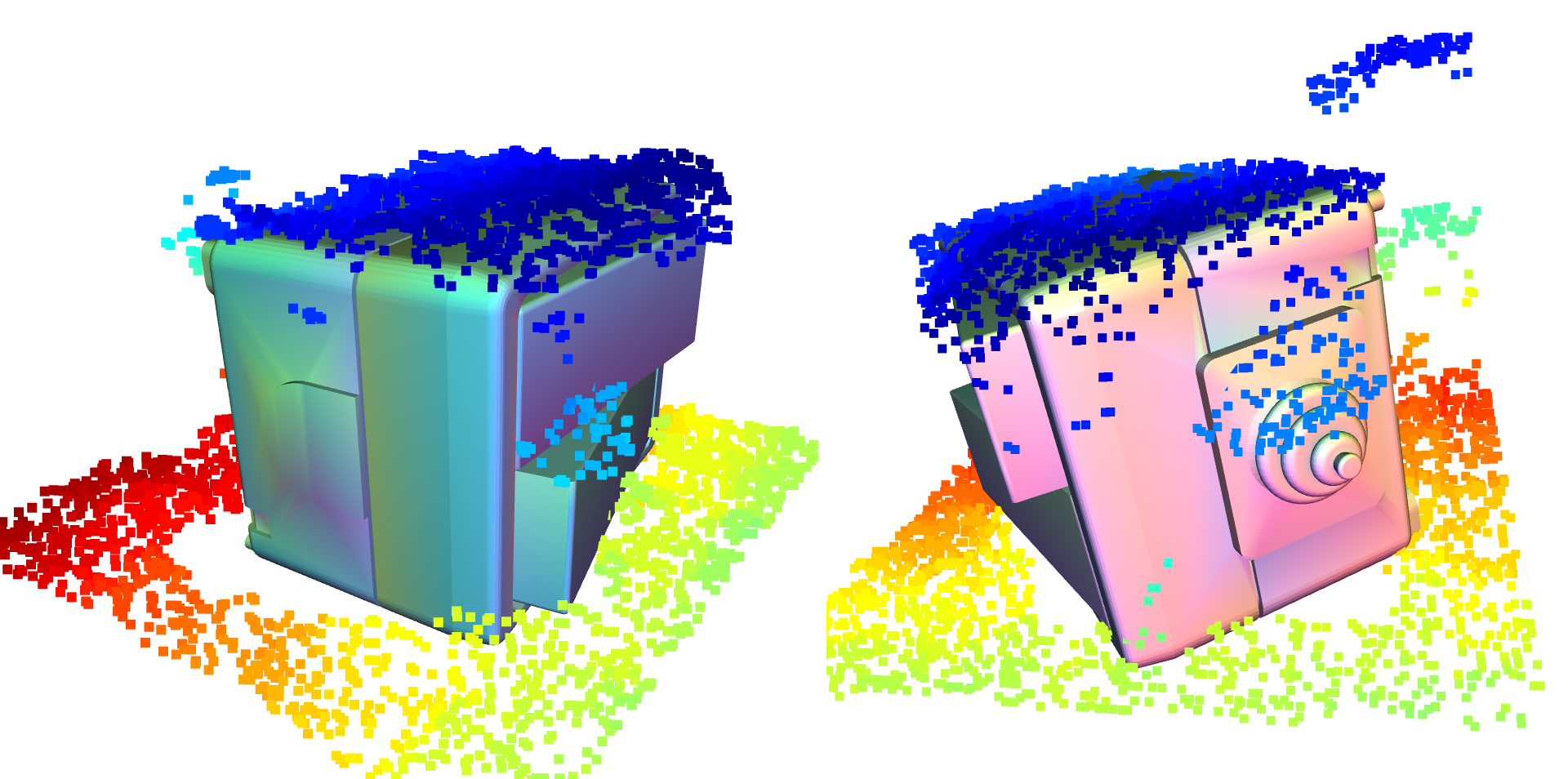}
    \caption{Different views of the pose estimation of T-LESS object 25 in the point cloud.}
    \label{fig:tless_example}
\end{figure}

\begin{figure}[t]
\centering
    \subfloat[Ground truth.]{\includegraphics[width=.48\linewidth]{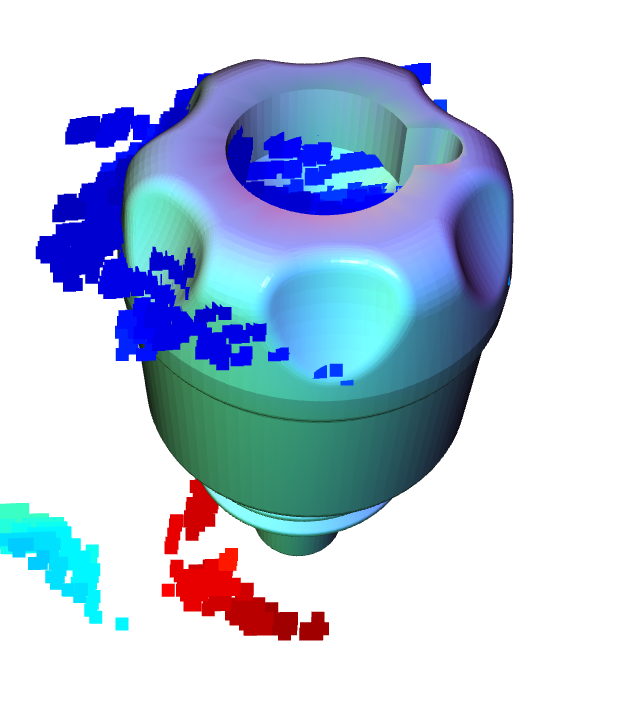}}\
    \subfloat[Estimated pose.]{\includegraphics[width=.48\linewidth]{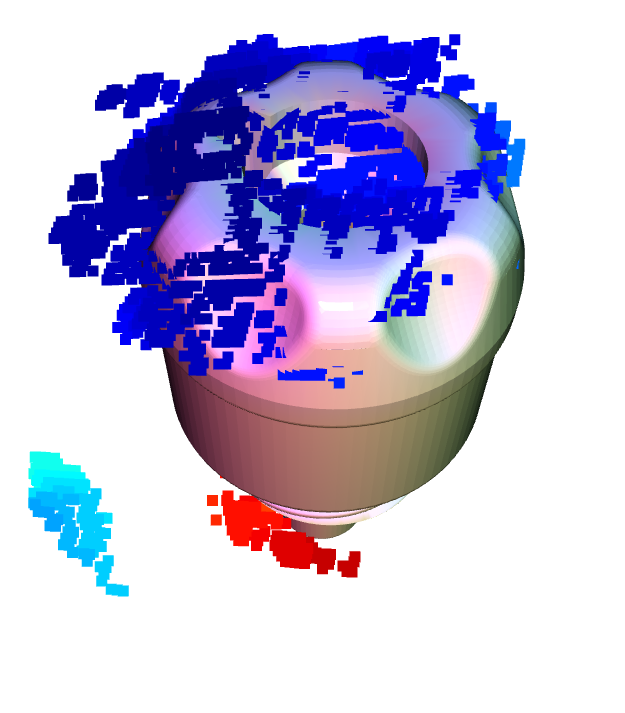}} 
   \caption{Comparison of ground truth and estimated pose of object 1 in the point cloud.}
   \label{fig:tless_example2}
\end{figure}

\begin{table}[t]
\centering
\caption{Translation and rotation errors (in mm and degrees) for three instances of object 10 in the ITODD \cite{drost2017introducing} validation dataset. Results for SpyroPose and our method.}
\label{tab:spyro_results}
    \begin{tabular}{llcccc}
    \toprule
     & Method & Avg. & 1 & 2 & 3 \\
    \midrule
    \multirow{2}{*}{Translation}
     & SpyroPose    & 3.64 & 2.80 & 1.18  & 6.93 \\
     & Ours         & 1.76 & 2.81 & 1.82 & 0.64 \\
    \midrule
    \multirow{2}{*}{Rotation}
     & SpyroPose    & 3.12 & 1.48 & 1.89 & 5.98 \\
     & Ours         & 2.19 & 3.08 & 1.73 & 1.75 \\
    \bottomrule
    \end{tabular}
\end{table}

To compare our algorithm with SpyroPose, we use the same test objects from T-LESS and measure the average log-likelihood. As in SpyroPose, we train on the synthetic data and test on both the synthetic and the real test images. For both SpyroPose and our method, the initial detections are taken from the ground truth.
The synthetic images are the PBR images from the BOP dataset \cite{sundermeyer2023bop}. The PBR rendering adds no noise to the depth data, and the resulting point clouds are therefore perfect projections of the visible objects. Thus, our added noise is the only data augmentation. We, therefore, also show results with our augmentation added to the synthetic test data. We use the same augmentation as implemented in \cite{11372092}. The results are shown in Table~\ref{tab:multiview}.

From the results, we see that on the synthetic data our method outperforms SpyroPose on all objects. We also show results with the augmentation added during test time and demonstrate almost identical performance with and without it. However, for the real test data, the performance is drastically different. Here, SpyroPose performs much better than our method, and for object 27 it is close to its performance on the synthetic data. This is potentially due to the large noise of the depth sensor. Examples of the point cloud fitted to the pose estimate are shown in Fig.~\ref{fig:tless_example} and Fig.~\ref{fig:tless_example2}. From the images, it can be seen that the point clouds are very noisy, and the ground truth pose does not fit particularly well with the data. As such, with a more precise sensor, performance would likely be more similar to that on the synthetic data.

We, therefore, compare the methods on the ITODD dataset \cite{drost2017introducing}, which uses an industrial structured-light sensor. As the ITODD test set has no public ground truth, we use the validation scene and compare on object 10, which appears as three fully visible instances in the same image. Both methods are initialized from the same detection, and we report the translation and rotation error of the expected pose in Table~\ref{tab:spyro_results}. The two methods have different strong points, but neither dominates. On translation, SpyroPose has a lower error on two of the three instances, where the methods are within $0.7$\,mm of each other, while our method has a much lower error on instance 3, where SpyroPose has an error of $6.9$\,mm. The lower average translation error of our method is, therefore, caused by this single instance. On rotation, SpyroPose has a lower error on one of the three instances, while our method has a lower error on the other two and on average. With only three instances, no strong conclusions can be drawn, but the results indicate that with a precise sensor our method is on par with SpyroPose. 

\subsection{Reflection and Rotation}

The other pose distribution estimation method using point cloud data is presented in \cite{11372092}. The dataset consists of two different object types placed in homogeneous bins captured with a modern 3D sensor \cite{zividm70}. The objects are used in a real task with a framework created to ensure robust feeding by using the uncertainty information \cite{hagelskjaer2026towards}. The training data is synthetic PBR data similar to \cite{sundermeyer2023bop}, and the training follows the previous experiments. However, this method only predicts the \textbf{SO(2)} distribution around the major rotation axis, together with the reflection of the object, and requires an initial pose estimate providing the translation and the axis of the major rotation. The dataset, therefore, measures the ability to predict the correct reflection of the object and the full correct rotation. When comparing against \cite{11372092}, we, therefore, use the same metric, while actually predicting the full \textbf{SE(3)} pose. For rotation, a pose is considered correct if it is within 15 degrees of the ground truth, while for reflection we measure the angular distance of the symmetry axis, also with a 15-degree threshold. 

As in \cite{11372092}, a rotation prediction is only made if the 99\% confidence interval is within 15 degrees. To make predictions for reflection, we use Equation~\ref{eq:cylinder} from Section~\ref{sec:method:symmetries}. Results for our method are shown in Table~\ref{tab:rotopose}. 
From the results, it is seen that our method outperforms \cite{11372092} on all tasks. Thus, even though we estimate the full \textbf{SE(3)} pose, our method is still better at determining the rotation, and by using Equation~\ref{eq:cylinder} we also outperform it on reflection. It could, therefore, be possible to extend the framework in \cite{hagelskjaer2026towards} to use \textbf{SE(3)} distributions.

\begin{table}[t]

    \centering
    \caption{Coverage (\%) for prediction of reflection and rotation on real test data. For both methods, the precision is 100\%.}
    \label{tab:rotopose}
    \begin{tabular}{lcccc}
             & \multicolumn{2}{c}{Object 1} & \multicolumn{2}{c}{Object 2} \\
             
    Method                  & Reflection     & Rotation    & Reflection     & Rotation   \\
    \toprule
    \cite{11372092}         & 87           & 4.5         & 43             & 31           \\
    Ours                    & 99           & 9.5         & 48.5           &  40.5        \\
    \bottomrule
    \end{tabular}
\end{table}

\subsection{Ablation Study}

\begin{table}[t]
    \centering
    \caption{Ablation study with LL\textuparrow{} of object 10 in ITODD, along with the resulting FPS.}
    \label{tab:ablation}
\begin{tabular}{lrrr}

                                    & PBR LL\textuparrow{}        & Real LL\textuparrow{}      & FPS    \\
                                    \toprule
    Ours                            & 26.6   & 18.9  & 42.5 \\
    Ours (w/o voxel)                & 27.2   & 19.2  & 14.5 \\
    Ours (only voxel)               & 26.5   & 18.5  & 46.1 \\
    Ours (16 keypoints)             & 25.2   & 16.5  & 59.5 \\
    Ours (64 keypoints)             & 25.5   & 21.0  & 28.3 \\
    Ours (\cite{11372092} backbone, w/o voxel) & 18.5   & 16.0  & 2.4 \\
    \bottomrule
    \end{tabular}
\end{table}

To evaluate the effectiveness of our proposed method, we perform an ablation study comparing several variations of the approach. We evaluate the log-likelihood of object 10 from ITODD, again using the validation data, together with the resulting inference speed in frames per second (FPS). We compare our proposed method with five variants: using the voxel grid lookup table also in the final recursion, omitting the voxel grid, reducing the number of keypoints to 16, as in SpyroPose, increasing it to 64, and finally, replacing the proposed backbone with the DGCNN backbone from \cite{11372092}. All experiments are conducted using an NVIDIA GeForce RTX 5090 GPU. The results are shown in Table~\ref{tab:ablation}. The results show that while the voxel grid lookup table introduces a slight reduction in log-likelihood, it more than doubles the FPS. Using the voxel grid lookup table also in the final recursion results in a slightly higher FPS but further decreases the log-likelihood. The results also show that using the voxel grid provides a more favorable trade-off between log-likelihood and inference speed than reducing the number of keypoints. Increasing the number of keypoints to 64 gives the highest log-likelihood on the real data, while still achieving a higher FPS than the method without the voxel grid lookup table. Finally, the transformer-based backbone substantially improves both inference speed and log-likelihood compared with the DGCNN backbone.

\section{Conclusion}

In this paper, we introduce the first hierarchical grid-based \textbf{SE(3)} pose distribution estimation method operating entirely on point cloud data. Our method is an adaptation of SpyroPose to 3D point clouds, using a modern transformer-based backbone combined with a voxel grid lookup table for keypoint matching. The method is compared with SpyroPose and with a method for \textbf{SO(2)} distribution estimation using only point cloud data. Our method is consistently better than the other point cloud-based method. Our method outperforms SpyroPose on the synthetic data, but performs worse on the real data. This is likely a result of the low quality of the depth data, and with better sensing technology, our method is on par with SpyroPose. Here, an interesting observation is that SpyroPose obtains a lower translation error on most instances, while our method is better at estimating rotation. This motivates combining the methods into a multi-modal \textbf{SE(3)} pose estimator, which is the obvious next step for future work. Another interesting direction for future work would be the integration of the method into robotic tasks, such as the framework in \cite{hagelskjaer2026towards}. Furthermore, one could experiment with the regularization by improving the data augmentation, or improve the architecture of our method, for example by using trilinear interpolation in the voxel grid lookup table. Finally, the backbone could be changed to a vision-language model such as PointLLM \cite{xu2024pointllm}, where textual context could improve the performance, or potentially allow zero-shot pose distribution estimation.

\bibliographystyle{IEEEtran}
\bibliography{main}

\end{document}